\PassOptionsToPackage{table}{xcolor}
\documentclass[letterpaper]{article} 
\usepackage[preprint]{aaai2027}  
\usepackage[hyphens]{url}  
\usepackage{graphicx} 
\usepackage{natbib}  
\usepackage{caption} 
\usepackage{iftex}
\ifPDFTeX
\fi
\usepackage{algorithm}
\usepackage{algorithmic}

\usepackage{newfloat}
\usepackage{listings}
\usepackage{latexsym}
\usepackage[T1]{fontenc}
\usepackage[utf8]{inputenc}
\usepackage{microtype}
\usepackage{graphicx}
\usepackage{booktabs}
\usepackage{multirow}
\usepackage{amsmath}
\usepackage{amssymb}
\usepackage{algorithm}
\usepackage{algorithmic}
\usepackage{subcaption}
\usepackage[table]{xcolor}

\usepackage[most]{tcolorbox}
\usepackage{listings}
\lstdefinestyle{promptstyle}{
    basicstyle=\ttfamily\scriptsize,
    breaklines=true,
    columns=fullflexible,
    keepspaces=true,
    showstringspaces=false
}
\DeclareCaptionStyle{ruled}{labelfont=normalfont,labelsep=colon,strut=off} 
\floatstyle{ruled}
\newfloat{listing}{tb}{lst}{}
\floatname{listing}{Listing}
\ifPDFTeX
\fi

\title{SteerNavy: A Small Navigator That Learns When to Accept and How to Repair LLM Reasoning}
\author{
    Jiaxiang Chen\textsuperscript{\rm 1},
    Zhuo Wang\textsuperscript{\rm 1,2},
    Yuxuan Ye\textsuperscript{\rm 1},
    Zenglin Xu\textsuperscript{\rm 1,3,*}
}
\affiliations{
    \textsuperscript{\rm 1}Fudan University\\
    \textsuperscript{\rm 2}Shanghai Innovation Institute\\
    \textsuperscript{\rm 3}Shanghai Academy of AI for Science\\
    jiaxiangchen23@m.fudan.edu.cn, zenglinxu@fudan.edu.cn
}

\begin{document}

\maketitle
\begingroup
\renewcommand{\thefootnote}{\fnsymbol{footnote}}
\footnotetext[1]{Corresponding author.}
\endgroup

\providecommand{\method}{SteerNavy}
\providecommand{\navymodel}{Navy}
\providecommand{\execmodel}{Exec}

\begin{abstract}
Existing approaches often improve a fixed LLM using reasoning procedures
designed or optimized before inference. Without online control over the
evolving reasoning state, these procedures may continue after a satisfactory
solution has been reached or fail to provide targeted guidance when errors
arise. We therefore recast reasoning improvement as learning to navigate an
evolving reasoning trajectory.
We introduce SteerNavy, a framework that pairs a small navigator (e.g., 2B parameters) with a fixed
LLM executor. From the visible reasoning history, the navigator learns when to
accept the current attempt and, otherwise, how to guide its repair. During
training, a verifier evaluates each navigation outcome, yielding four types of
training signals: correct stops, repair supervision, false stops, and missed stops.
An adaptive data loop reinforces successful decisions while correcting the
remaining navigation failures.
Across mathematical reasoning, code generation, and tool-use tasks, SteerNavy
outperforms strong prompting, refinement, test-time search, and workflow-learning
baselines while achieving a better performance--inference-cost trade-off. The
learned navigator also generalizes across tasks and transfers across executor
models, showing consistent benefits for both proprietary and open-weight LLMs.
These results demonstrate that reasoning navigation can be learned as a
lightweight, reusable policy without modifying the executor.
\end{abstract}

\section{Introduction}

Large language models (LLMs) have become capable solvers for mathematics,
programming, and tool-use tasks. Yet some failures arise not only from limited
task-solving ability, but also from how an ongoing attempt is handled. A model
may continue along an unproductive path, accept an incomplete answer too early,
or make a generic revision that does not address the current error. These cases
raise two closely related questions:
\emph{when should the current reasoning be accepted, and otherwise, how should
the executor be guided to repair it?}

\begin{figure}[t]
    \centering
    \includegraphics[width=\linewidth]{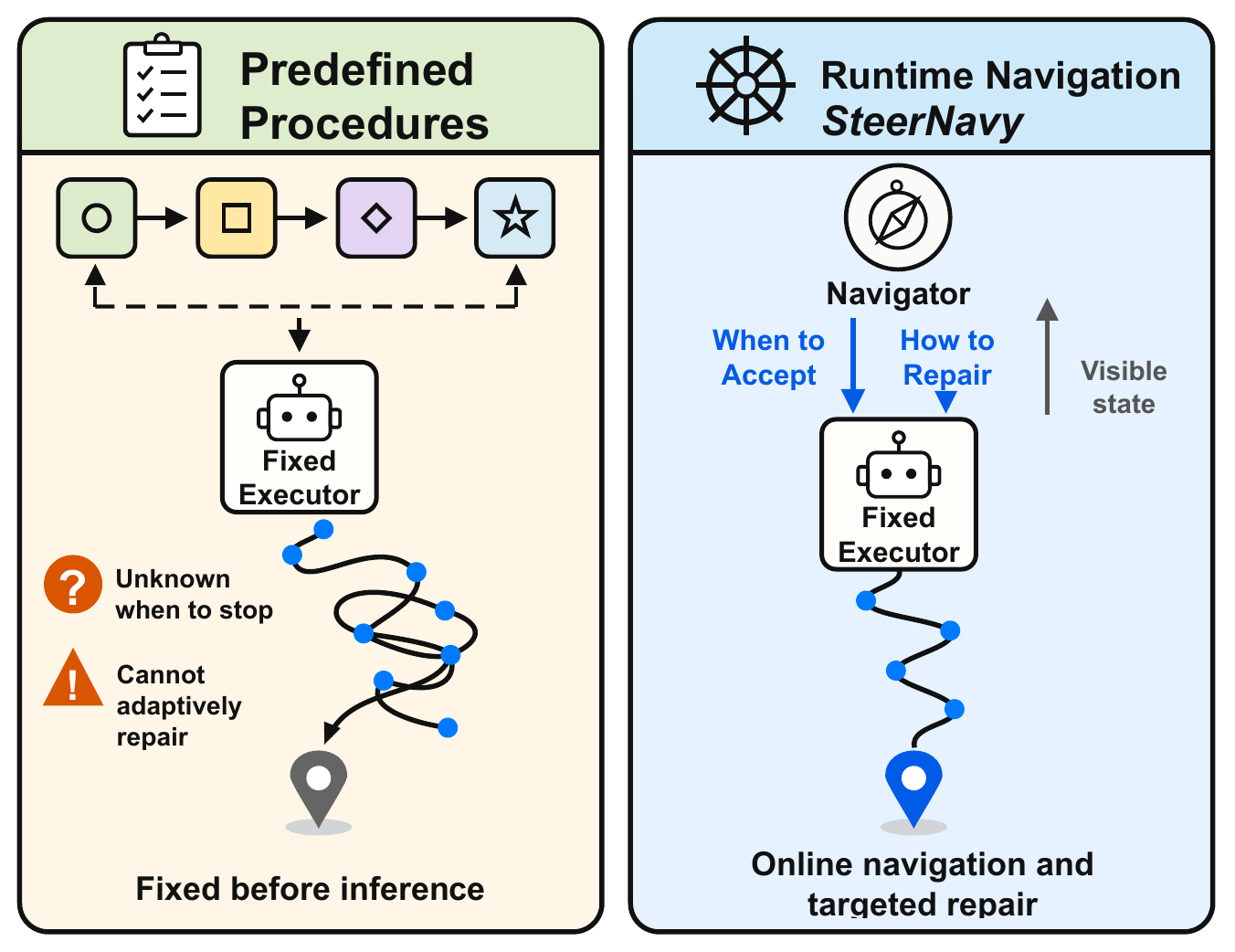}
    \caption{
    Conceptual comparison between predefined reasoning procedures and
    \method{}. A predefined procedure is fixed before inference and may not
    know when to stop or how to adapt its repair. \method{} adds a small
    Navigator that observes the current reasoning state and learns
    \emph{when to accept} and \emph{how to guide repair} for a fixed Executor.
    }
    \label{fig:motivation}
\end{figure}

Existing approaches typically improve a fixed LLM by designing or optimizing a
reasoning procedure before inference. These include prompting and prompt
optimization \citep{cot,ape,opro,gepa,dspy,textgrad}, refinement and search
procedures \citep{self-refine,self-correct,reveal,reflexion,tot,got,aot,fot},
and automatically designed or optimized agentic workflows
\citep{adas,aflow}. Although these procedures may be multi-step or learned,
they largely determine in advance how reasoning should continue, revise, or
search. As a result, they may continue after a satisfactory solution has been
reached or trigger a generic retry when targeted repair is needed.
Figure~\ref{fig:motivation} illustrates this distinction.

We introduce \method, a framework that pairs a fixed LLM Executor
\execmodel{} with a small learned Navigator \navymodel{}. At each turn, the
Navigator reads the visible reasoning history and produces one of two outputs:
\textsc{Accept}, which terminates the process, or \textsc{Repair} together
with concise, actionable guidance for the Executor's next attempt. The
Navigator does not replace the Executor or generate a complete solution
itself. The Executor remains responsible for solving the task, while the
Navigator specializes in deciding when the current reasoning is sufficient
and how an unsuccessful attempt should be repaired.

We train the Navigator from verifier-annotated multi-turn Exec--Navy
trajectories. A hidden Verifier evaluates each Executor attempt and categorizes
the corresponding navigation outcome as \emph{Correct Stop},
\emph{Repair Success}, \emph{False Stop}, or \emph{Missed Stop}. The first two
capture successful acceptance and repair behavior, whereas the latter two
identify premature and unnecessary stopping decisions. As the Navigator
improves, an adaptive data loop adjusts the sampling proportions of these four
outcomes according to its current performance, placing more supervision on the
remaining weaknesses. The Verifier is used only for offline data construction;
at inference time, the Navigator relies solely on the visible reasoning
history.

We evaluate \method{} across mathematical reasoning, code generation, and
tool-use tasks. It outperforms strong prompting, refinement, test-time search,
memory, and workflow-learning baselines while achieving a better
performance--inference-cost trade-off. The learned Navigator also generalizes
across tasks and transfers across Executor models, including direct transfer
between proprietary and open-weight LLMs. These results suggest that
acceptance and repair guidance can be learned as a lightweight, reusable
capability without modifying the Executor.

Our contributions are:
\begin{itemize}
    \item \textbf{Small-model navigation for fixed LLM Executors.}
    We introduce a two-model framework in which a lightweight Navigator
    observes the visible reasoning history and learns when to accept the
    Executor's current attempt and how to guide its repair.

    \item \textbf{Adaptive learning from four navigation outcomes.}
    A hidden Verifier categorizes navigation outcomes as \emph{Correct Stop},
    \emph{Repair Success}, \emph{False Stop}, or \emph{Missed Stop}. Based on the
    Navigator's current outcome distribution, we dynamically adjust the four-way
    training mixture to allocate more supervision to its dominant failure modes.

    \item \textbf{Effectiveness, efficiency, and transfer.}
    Across mathematics, code generation, and tool use, \method{} improves over
    prompting, refinement, search, memory, and workflow-learning methods,
    achieves a favorable performance--cost trade-off, and transfers across
    tasks and Executor models.
\end{itemize}

\section{Related Work}

\paragraph{Test-time reasoning and search.}
Chain-of-thought prompting, self-consistency, and test-time search improve
reasoning by generating or comparing candidate solutions
\citep{cot,selfconsistency,tot,got,fot}. Although
effective, these methods mainly prescribe how inference should expand or
compare candidates. They do not explicitly train a separate model to observe
the current trajectory and determine when the existing attempt is already
sufficient. \method{} instead learns a small Navigator that decides
\emph{when to accept} the Executor's current reasoning and when further
intervention is needed.

\paragraph{Prompt, workflow, and experience optimization.}
Prompt optimization methods learn improved instructions for a fixed LLM
\citep{opro,gepa}, while workflow-learning methods optimize multi-step agentic
procedures \citep{adas,aflow}. Memory-based approaches reuse reasoning
experience or workflows from previous tasks \citep{reasoningbank,awm}.
\citet{srgr} extract structured guidelines from successful trajectories and
failure reflections, then combine stepwise execution with refinement.
Guideline Forest reuses experience-induced reasoning guidelines
\citep{guidelineforest}, while AI2Agent combines guideline-driven deployment
with adaptive debugging \citep{ai2agent}. These
methods represent reusable behavior as prompts, workflows, or retrieved textual
experience. In contrast, \method{} internalizes navigation behavior in a small
parameterized model that adapts its decision to the visible state of the
ongoing attempt.

Related financial-domain applications include FinHEAR, FinEvo, and MetaPS
\citep{finhear,finevo,metaps}.

\paragraph{Feedback and refinement.}
Self-refinement and reflection methods use critiques to revise an initial
output across multiple attempts \citep{self-refine,self-correct,reflexion}.
They establish the value of feedback, but typically apply it through a
predefined revision loop or generate a new critique at inference time.
Process supervision learns to evaluate intermediate reasoning steps
\citep{lightman2023verify}.
\method{} instead trains a dedicated Navigator from verifier-labeled
trajectories. At inference time, the Verifier is removed, and the Navigator
independently decides when to accept the current reasoning and, otherwise,
produces actionable guidance for \emph{how to repair} it. It therefore serves
not only as a correctness judge, but as a learned interface between evaluation
and the Executor's next action.

\section{Method}

\begin{figure*}[t]
    \centering
    \includegraphics[width=\linewidth]{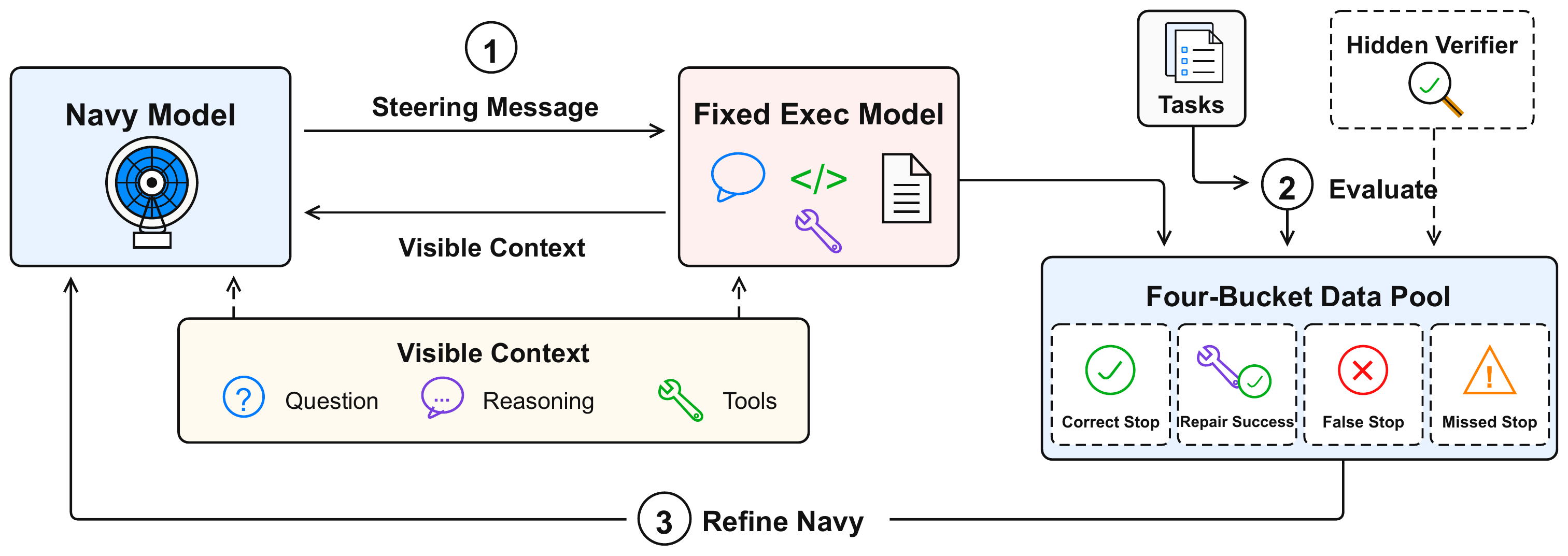}
    \caption{
    Overview of \textbf{SteerNavy}. A fixed Executor produces a reasoning
    attempt, and a small Navigator observes the visible interaction history.
    The Navigator either accepts the current attempt or provides concise
    guidance for its repair. During training, a hidden Verifier labels each
    navigation step into one of four outcomes, whose sampling proportions are
    adjusted according to the Navigator's current behavior. The Verifier is
    removed at inference time.
    }
    \label{fig:framework}
\end{figure*}

\subsection{Problem Formulation}

Let $E$ denote a fixed LLM Executor. Existing methods typically design or
optimize a reasoning procedure $\mathcal{P}_{\phi}$ before inference. Given a
task $x$, the Executor follows this procedure to obtain
\[
    e_{\mathrm{final}}=\mathcal{P}_{\phi}(E,x).
\]
Although $\mathcal{P}_{\phi}$ may contain multiple rounds, search, or
refinement, its intervention rules are largely determined before the current
reasoning trajectory unfolds.

SteerNavy instead pairs the fixed Executor with a learned Navigator
$N_{\theta}$ that responds to the current reasoning state. At step $t$, the
Navigator observes the visible history
\[
    h_t=(x,e_1,n_1,\ldots,e_t),
\]
including previous Executor attempts, Navigator messages, and visible tool or
test feedback. Reference answers and hidden Verifier signals are excluded.

The Navigator produces either an acceptance decision or a repair decision
together with actionable guidance:
\[
    N_\theta(h_t)
    =
    \begin{cases}
        \textsc{Accept},\\
        (\textsc{Repair},m_t),
    \end{cases}
\]
where $m_t$ specifies how the current attempt should be improved. The
interaction proceeds as
\[
    \begin{cases}
        e_{\mathrm{final}}=e_t,
        & N_\theta(h_t)=\textsc{Accept},\\[2pt]
        e_{t+1}\sim E(\cdot\mid h_t,m_t),
        & N_\theta(h_t)=(\textsc{Repair},m_t).
    \end{cases}
\]

The process terminates when the Navigator accepts an attempt or reaches the
maximum number of rounds. The Executor remains responsible for solving the
task, while the Navigator learns when its reasoning should be accepted and how
its repair should be guided.

\subsection{Verifier-Guided Navigation Data}

We collect multi-turn rollouts from the Executor--Navigator interaction. After
each rollout, a hidden Verifier evaluates every Executor attempt:
\[
    v_t=V(x,e_t)\in\{0,1\},
\]
where $v_t=1$ indicates that $e_t$ satisfies the task-specific evaluation
criterion. Verifier judgments and diagnostics are used only for offline data
construction and are never included in the Navigator's input.

We retain four types of navigation outcomes for supervision:
\[
c_t =
\begin{cases}
\mathrm{CS}, & v_t=1,\ a_t=\textsc{Accept},\\
\mathrm{RS}, & v_t=0,\ a_t=\textsc{Repair},\ v_{t+1}=1,\\
\mathrm{FS}, & v_t=0,\ a_t=\textsc{Accept},\\
\mathrm{MS}, & v_t=1,\ a_t=\textsc{Repair}.
\end{cases}
\]

Here, \emph{Correct Stop} (CS) denotes timely acceptance of a valid attempt,
while \emph{Repair Success} (RS) denotes guidance that turns an invalid
attempt into a valid one. \emph{False Stop} (FS) captures premature
acceptance, and \emph{Missed Stop} (MS) captures unnecessary repair of an
already valid attempt.

CS and RS examples preserve successful Navigator outputs. MS examples are
relabelled with an \textsc{Accept} target, while FS examples are converted
into \textsc{Repair} targets with concise messages constructed from offline
Verifier diagnostics. Repair attempts that do not improve the following
Executor output are not retained as positive repair examples, but remain part
of the rollout statistics used for adaptive balancing.

This construction teaches the Navigator both when the current reasoning should
be accepted and what guidance can successfully repair it.

\subsection{Adaptive Data Balancing}

The distribution of navigation outcomes changes as the Navigator improves.
A fixed training mixture may therefore overemphasize resolved errors while
underrepresenting newly emerging ones.

At training round $k$, we summarize the current rollouts using
\[
    f_k=\frac{n_k^{\mathrm{FS}}}{T_k},
    \qquad
    m_k=\frac{n_k^{\mathrm{MS}}}{T_k},
    \qquad
    g_k=\frac{s_k^{\mathrm{final}}-s_k^{(1)}}{R_k},
\]
where $T_k$ is the number of Verifier-labeled navigation steps and $R_k$ is
the number of rollouts. The quantities $f_k$ and $m_k$ are the false- and
missed-stop rates, while $g_k$ measures the gain in solved rate from the first
Executor attempt to the final attempt. We further define
\[
    u_k=\max(0,\,0.10-g_k)
\]
to represent the need for additional repair supervision when the interaction
loop provides limited improvement.

We maintain a stable global composition: $70\%$ of the next training set is
allocated to successful outcomes (\emph{CS} and \emph{RS}), and $30\%$ to
calibration outcomes (\emph{FS} and \emph{MS}). Within each group, the
sampling proportions are adjusted according to $(f_k,m_k,u_k)$. A higher
false-stop rate increases FS supervision, a higher missed-stop rate increases
MS and CS supervision, and a lower interaction gain increases RS supervision.

The updated mixture is used to construct the next-round training set. Adaptive
balancing therefore preserves a stable overall structure while shifting
supervision toward the Navigator's current weaknesses. Exact weighting,
clipping, bucket completion, and sampling rules are provided in
the supplementary section on adaptive data balancing.

\subsection{Navigator Training and Inference}

Each selected example is serialized as a supervised dialogue. The input
contains the task and visible interaction history, while the target follows the
structured format
\begin{quote}
\small
\texttt{Judgment: Correct/Incorrect}\\
\texttt{Message to Exec: ...}
\end{quote}

A \texttt{Correct} judgment corresponds to \textsc{Accept}. An
\texttt{Incorrect} judgment corresponds to \textsc{Repair}, and the
accompanying message provides guidance for the Executor's next attempt.

The task, Executor outputs, and previous interaction turns are retained as
context but masked from the loss. Only tokens in the target Navigator response
are supervised using the standard autoregressive objective:
\[
    \mathcal{L}
    =
    -\sum_i M_i\log p_\theta(y_i\mid y_{<i}),
\]
where $M_i=1$ for target Navigator tokens and $M_i=0$ otherwise.

Training proceeds iteratively. At each round, the current Navigator interacts
with the same fixed Executor, the hidden Verifier constructs the four
supervision pools, and the next training set is sampled using the updated
mixture. Checkpoint selection follows the evaluation protocol in Experimental
Setup; no independent validation split is used.

At inference time, only the trained Navigator and the fixed Executor are used.
The Navigator observes the visible interaction history and either accepts the
current attempt or provides actionable guidance for the Executor's next
attempt.

\section{Experiments}

\subsection{Experimental Setup}

\subsubsection{Datasets and Metrics}

We evaluate \method{} on six benchmarks spanning mathematical reasoning, code
generation, and function calling. MATH \citep{MATH} and AIME evaluate
mathematical reasoning; HumanEval \citep{humaneavl}, MBPP \citep{mbpp}, and
LiveBench Code \citep{white2024livebench} evaluate code generation; and BFCL
\citep{patil2025bfcl} evaluates structured function calling.

Each benchmark is divided into a training split and a held-out test split.
Training data are used to construct Navigator supervision or, where applicable,
to optimize prompts, memories, and workflows. All reported results are measured
on the held-out test split using the corresponding task-specific verifier. For
BFCL, we use the non-multiturn subset because its multiturn setting requires a
different interaction protocol. Dataset sizes, split construction, and verifier
details are provided in the Appendix.

For Navigator checkpoint selection, each iteration's test accuracy is averaged
over three evaluations, and we report the highest mean across iterations.
There is no independent validation set. Averaging reduces decoding variability
but does not remove the selection bias introduced by choosing checkpoints on
the test split; the reported scores should be interpreted with this limitation.

\subsubsection{Baselines}

We evaluate all methods with two fixed Executors: the proprietary
GPT-5.4-mini and the open-weight Qwen3.5-9B. To assess transfer beyond these
two Executors, we additionally evaluate GPT-5.6-luna and Gemma 4-12B in the
cross-Executor experiments. Executor parameters remain
unchanged throughout evaluation. We compare against four classes of baselines:
\textbf{1) Test-time reasoning:} CoT uses a single completion, CoT-SC \citep{selfconsistency}
aggregates multiple sampled solutions, and Reflexion iteratively revises an
initial attempt; \textbf{2) Prompt optimization:} OPRO and GEPA optimize the
Executor prompt on the training split; \textbf{3) Memory-based methods:}
Reasoning Bank and AWM construct and reuse experience from training tasks; and
\textbf{4) Workflow optimization:} ADAS and AFlow automatically design or
optimize multi-step reasoning workflows. In contrast, \method{} trains a small
Navigator that observes the ongoing trajectory, decides when to accept the
current attempt, and otherwise provides targeted repair guidance.

\subsubsection{Implementation Details}

Unless otherwise stated, decoding uses a temperature of $0.2$. CoT uses one
Executor completion, while CoT-SC uses three samples. Reflexion, memory-based
methods, and \method{} use at most three interaction rounds. Executor outputs
are capped at 4096 new tokens for mathematical reasoning and 2048 for code
generation and function calling. Navigator messages are capped at 256 new
tokens. OPRO and GEPA use five optimization iterations on the training split.
Additional prompts, training settings, and evaluation details are provided in
the Appendix.

\subsection{Main Results}
\label{sec:main-results}

Table~\ref{tab:main-results} compares all methods under both fixed-Executor
settings. Overall, \method{} achieves the highest macro-average with both
GPT-5.4-mini and Qwen3.5-9B.

With GPT-5.4-mini, \method{} reaches an average pass rate of 74.73, improving
over CoT by 10.98 percentage points and over the strongest baseline, GEPA, by
3.29 points. It achieves the best result on five of the six benchmarks. The
only exception is MATH, where its score of 66.67 is below the best baseline
score of 68.89 obtained by ADAS.

With Qwen3.5-9B, the natively trained Navigator reaches a macro-average of
68.38, compared with 52.14 for CoT. The improvement is particularly pronounced
on AIME, MATH, and BFCL, indicating that navigation is useful when success
depends not only on generating a candidate answer, but also on recognizing
whether it is sufficient and repairing it when necessary.

\begin{table*}[!t]
\centering
\footnotesize
\renewcommand{\arraystretch}{1.06}
\setlength{\tabcolsep}{3.5pt}

\newcommand{\best}[1]{\textbf{#1}}
\newcommand{\na}{--}

\caption{
Held-out pass rates (\%) across six benchmarks with two fixed Executors.
Avg. denotes the macro-average over all benchmarks.
Best results are bolded within each Executor setting.
Improvement denotes the absolute Avg. gain over CoT under the same Executor.
}
\label{tab:main-results}

\vspace{2pt}

\resizebox{0.98\textwidth}{!}{
\begin{tabular}{llcccccccc}
\toprule
\textbf{Executor}
& \textbf{Method}
& \textbf{HumanEval}
& \textbf{MBPP}
& \shortstack{\textbf{Live-Code}}
& \textbf{AIME}
& \textbf{MATH}
& \textbf{BFCL}
& \textbf{Avg.}
& \textbf{Improvement} \\
\midrule

\multirow{10}{*}{\shortstack[l]{GPT-5.4-mini}}
& CoT
& 91.84 & 81.11 & 70.13 & 35.00 & 64.44 & 40.00 & 63.75 & \na \\

& CoT-SC
& 95.92 & 83.33 & 71.43 & 33.33 & 67.78 & 40.00
& 65.30 & +1.55 \\

& Reflexion
& 95.92 & 83.70 & 67.44 & 31.67 & 58.89 & 36.74
& 62.39 & -1.36 \\

& OPRO
& 89.80 & 81.85 & 88.31 & 30.00 & 64.81 & 44.19
& 66.49 & +2.74 \\

& GEPA
& 92.86 & 83.33 & 89.61 & 48.33 & 67.04 & 47.44
& 71.44 & +7.69 \\

& Reasoning Bank
& 95.92 & 84.81 & 76.62 & 23.33 & 52.96 & 40.47
& 62.35 & -1.40 \\

& AWM
& 95.92 & 83.70 & 84.42 & 25.00 & 55.19 & 37.67
& 63.65 & -0.10 \\

& ADAS
& 91.84 & 82.96 & 77.53 & 43.33 & \best{68.89} & 36.28
& 66.81 & +3.05 \\

& AFlow
& 94.90 & 81.85 & 81.43 & 35.00 & 67.78 & 50.70
& 68.61 & +4.86 \\

\rowcolor[HTML]{DCEEFF}
& \textbf{\method{}}
& \best{96.94}
& \best{89.63}
& \best{90.90}
& \best{51.67}
& 66.67
& \best{52.56}
& \best{74.73}
& \best{+10.98} \\

\midrule

\midrule\multirow{10}{*}{\shortstack[l]{Qwen3.5-9B}}
& CoT
& 89.80 & 75.19 & 35.06 & 18.33 & 58.52 & 35.95
& 52.14 & \na \\

& CoT-SC
& 90.82 & 77.04 & 36.36 & 21.67 & 61.48 & 37.21
& 54.10 & +1.96 \\

& Reflexion
& 87.76 & 77.04 & 42.86 & 23.33 & 62.96 & 32.56
& 54.42 & +2.28 \\

& OPRO
& 82.65 & 68.52 & 33.77 & 13.33 & 51.85 & 41.86
& 48.66 & -3.48 \\

& GEPA
& 88.78 & 78.52 & 38.96 & 16.67 & 53.70 & 34.88
& 51.92 & -0.22 \\

& Reasoning Bank
& 91.84 & \best{85.19} & \best{50.65} & 28.33 & 66.67 & 32.56
& 59.21 & +7.07 \\

& AWM
& 85.71 & 77.04 & 44.16 & 21.67 & 60.00 & 32.56
& 53.52 & +1.38 \\

& ADAS
& 92.86 & 81.48 & 42.86 & 35.00 & 78.52 & 41.86
& 62.10 & +9.96 \\

& AFlow
& 93.88 & 82.96 & 45.45 & 36.67 & 80.74 & 44.19
& 63.98 & +11.84 \\

\rowcolor[HTML]{DCEEFF}
& \textbf{\method{}}
& \best{97.96}
& 84.44
& 48.05
& \best{41.67}
& \best{90.74}
& \best{47.44}
& \best{68.38}
& \best{+16.24} \\

\bottomrule
\end{tabular}
}

\par\medskip
\begin{minipage}[t]{0.48\textwidth}
\vspace{0pt}
\begingroup
\centering
\small
\setlength{\tabcolsep}{4pt}
\renewcommand{\arraystretch}{1.45}
\begin{tabular}{lccc}
\toprule
\textbf{Configuration} & \textbf{BFCL} & \textbf{LiveCode} & \textbf{AIME} \\
\midrule
\rowcolor[HTML]{DCEEFF}
Full adaptive / main run & 52.56 & 90.90 & 51.67 \\
w/o correct-stop & 46.05 & 75.32 & 36.67 \\
w/o repair-success & 48.37 & 72.73 & 35.00 \\
w/o false-stop contrast & 51.63 & 72.73 & 38.33 \\
w/o missed-stop guard & 51.63 & 74.03 & 30.00 \\
\bottomrule
\end{tabular}
\captionof{table}{Four-outcome supervision ablations. Values are held-out pass rates
(\%) on BFCL, LiveBench Code, and AIME. Fixed versus adaptive balancing is
reported separately in Figure~\ref{fig:adaptive-balancing}.}
\label{tab:bucket-controls-main}
\endgroup

\end{minipage}\hfill
\begin{minipage}[t]{0.48\textwidth}
\vspace{0pt}
\centering
\includegraphics[width=\linewidth]{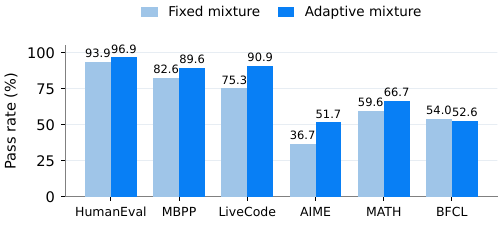}
\captionof{figure}{Fixed versus adaptive four-outcome balancing with
GPT-5.4-mini. Adaptive balancing improves pass rates on five of six benchmarks.}
\label{fig:adaptive-balancing}
\end{minipage}

\end{table*}


\subsection{Mechanism Analysis}
\label{sec:mechanism}

We examine whether the four Verifier-labeled outcomes provide complementary
supervision, whether adaptive balancing improves over a fixed mixture, and
whether acceptance and repair benefit from joint learning. Navigator capacity
and sensitivity to noisy training labels are analyzed in the supplement.

\subsubsection{Contribution of the Four Navigation Outcomes}
\label{sec:four-outcomes}

The Navigator is trained from four outcomes: \emph{Correct Stop},
\emph{Repair Success}, \emph{False Stop}, and \emph{Missed Stop}. Correct Stop
teaches timely acceptance, Repair Success preserves effective repair guidance,
False Stop corrects premature acceptance, and Missed Stop discourages
unnecessary continuation.

Table~\ref{tab:bucket-controls-main} compares the complete four-outcome
training set with variants that remove or modify individual outcomes. Removing
an outcome generally reduces performance, although the most influential
outcome varies across tasks. BFCL provides the clearest pattern: the complete
mixture outperforms every single-outcome removal, showing that acceptance
calibration and repair learning are complementary rather than interchangeable.



The four outcomes also provide a behavior-level diagnostic. Correct Stop and
Missed Stop reflect acceptance calibration, whereas Repair Success measures
whether the generated guidance helps the Executor improve. This decomposition
helps explain cases in which aggregate performance changes little even though
the Navigator's stopping and repair behaviors shift substantially.

\subsubsection{Adaptive Balancing and Mixture Controls}
\label{sec:adaptive-analysis}

We compare adaptive balancing with fixed and manually specified mixtures from
the same four outcome pools: pool construction determines the represented
behaviors, while balancing controls their emphasis each round. Current False
Stop and Missed Stop rates, together with repair-round gains, determine the
next mixture, tracking shifts from premature acceptance to overly cautious
revision of correct outputs.

Across all six benchmarks (Figure~\ref{fig:adaptive-balancing}), adaptive
balancing improves five tasks, led by LiveBench Code (+15.58 points) and AIME
(+15.00). MATH, HumanEval, and MBPP also improve, whereas BFCL drops by 1.39
points relative to the fixed mixture. The benefit is therefore broad, not
uniform.

Training need not improve monotonically: each Navigator update changes the
rollout distribution for the next training set. We report the highest
three-evaluation test mean across iterations, subject to the test-based
selection limitation in Experimental Setup. Training curves and sampling
ratios are provided in the Appendix.

\subsubsection{Joint Acceptance and Repair Learning}
\label{sec:joint-learning}

To distinguish joint navigation from a separately trained verifier and feedback
generator, Table~\ref{tab:joint-learning} compares which components receive
training while keeping the Executor frozen. The decoupled configuration uses
separate verification and repair models; SteerNavy learns both behaviors in
one Navigator. Joint learning reaches 65.04\% on BFCL, LiveBench Code, and
AIME, exceeding the trained decoupled system by 2.66 percentage points.
Training only verification or only repair yields smaller gains. Together with
the outcome ablations, these results support learning both acceptance and
repair, rather than treating either behavior as sufficient on its own.

\begin{table}[t]
\centering
\footnotesize
\setlength{\tabcolsep}{6pt}
\renewcommand{\arraystretch}{1.12}
\caption{Joint versus decoupled learning. Verifier and Repair indicate whether
each component is trained ($\checkmark$) or frozen ($\times$). Avg. is over
BFCL, LiveBench Code, and AIME, not all six benchmarks.}
\label{tab:joint-learning}
\begin{tabular}{lccc}
\toprule
\textbf{Configuration} & \textbf{Verifier} & \textbf{Repair} & \textbf{Avg. (\%)} \\
\midrule
Both frozen & $\times$ & $\times$ & 48.37 \\
Verifier trained & $\checkmark$ & $\times$ & 53.12 \\
Repair trained & $\times$ & $\checkmark$ & 57.65 \\
Both trained, decoupled & $\checkmark$ & $\checkmark$ & 62.38 \\
\rowcolor[HTML]{DCEEFF}
\textbf{SteerNavy, joint} & $\checkmark$ & $\checkmark$ & \textbf{65.04} \\
\bottomrule
\end{tabular}
\end{table}

\subsection{Generalization}
\label{sec:generalization}

We study whether the learned Navigator captures reusable acceptance and repair
behavior beyond the tasks and Executor used to construct its training data.

\begin{figure}[t]
    \centering
    \includegraphics[width=\linewidth]
    {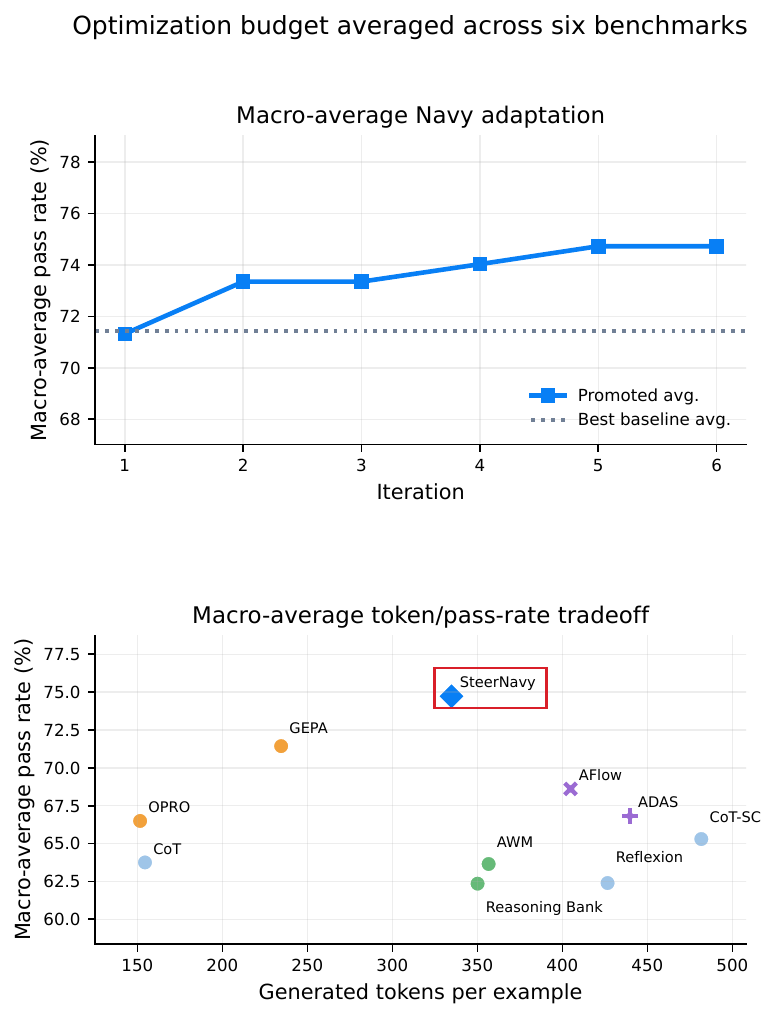}
    \caption{
    Optimization and inference budget. Top: macro-average performance across
    promoted Navigator checkpoints. Bottom: generated-output tokens per example
    versus held-out pass rate.
    }
    \label{fig:optimization-budget}
\end{figure}

\subsubsection{Cross-Task Transfer}
\label{sec:cross-task}

\begin{figure}[t]
    \centering
    \includegraphics[width=\linewidth]
    {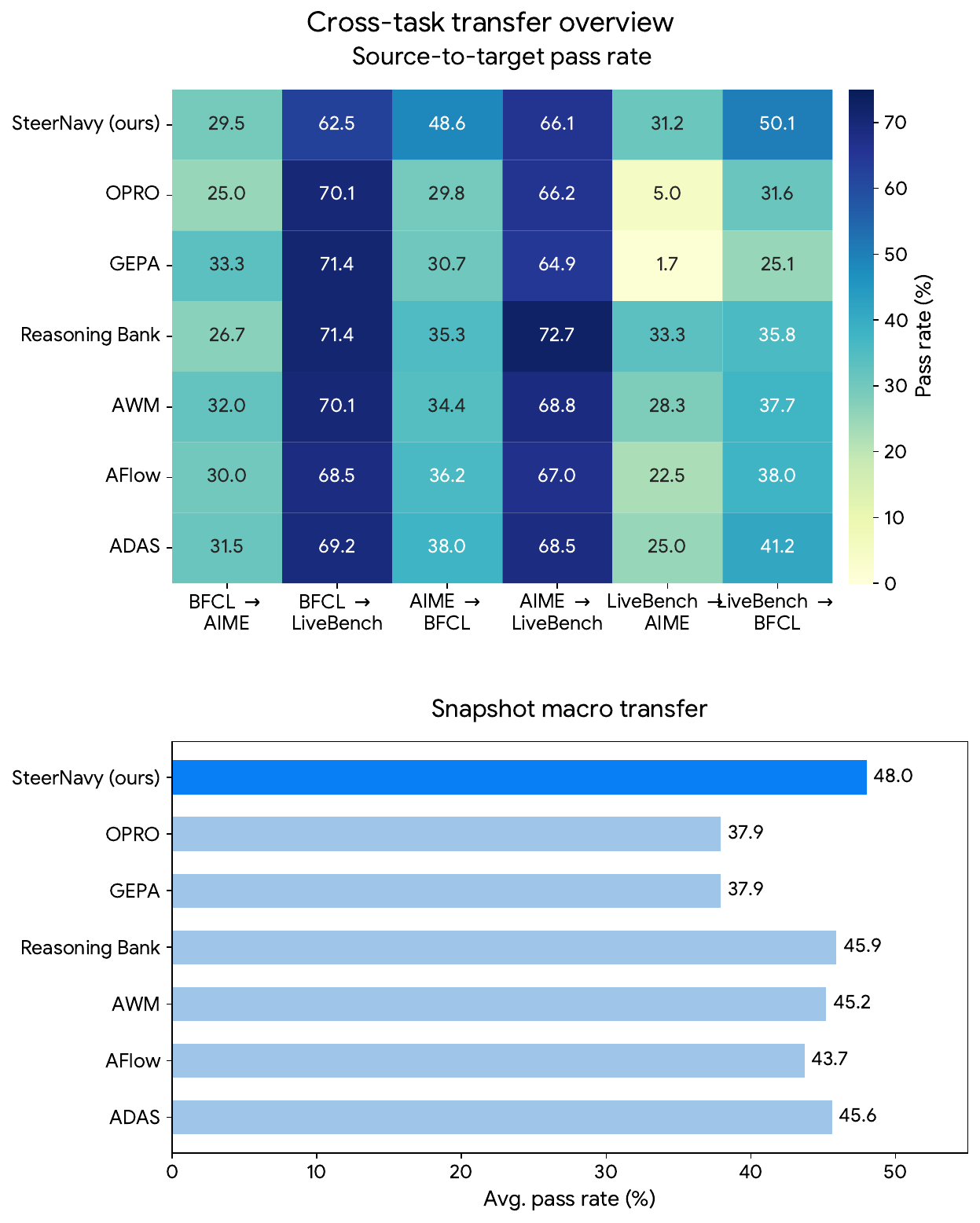}
    \caption{
    Cross-task transfer without target-side optimization. Each row transfers
    an artifact learned on a source task directly to a target-task test split.
    \method{} transfers the learned Navigator, whereas the baselines transfer
    optimized prompts, memories, or workflows.
    }
    \label{fig:cross-task-transfer}
\end{figure}

We evaluate whether the learned navigation behavior transfers beyond the task
used to construct it. For each source--target pair, we train or optimize an
artifact on the source-task training split and apply it directly to the target
test split, without target-side training, tuning, or selection. For
\method{}, the transferred artifact is the Navigator adapter. OPRO and GEPA
transfer source-optimized prompts, while Reasoning Bank and AWM transfer
memories or workflow artifacts constructed from the source task.
Figure~\ref{fig:cross-task-transfer} summarizes the source-to-target results.
Transfer remains sensitive to domain differences, particularly from BFCL to
math and code. This comparison ranks transferred artifacts, but does not
establish improvement over a target-side Executor without transfer. We
therefore treat it as exploratory evidence, distinct from cross-Executor
transfer and unified training on all six observed tasks.

\subsubsection{Cross-Executor Transfer}
\label{sec:cross-executor}

We further test whether a Navigator trained with one Executor can guide another
model family. A Navigator trained from GPT-5.4-mini trajectories is paired
directly with Qwen3.5-9B, GPT-5.6-luna, and Gemma 4-12B without retraining or
target-side adaptation. All settings use the same six tasks, inference
budgets, and 2B Navigator capacity. Executor-specific training updates only
the Navigator using rollouts from the corresponding frozen Executor.

\begin{figure}[t]
\centering
\includegraphics[width=\linewidth]{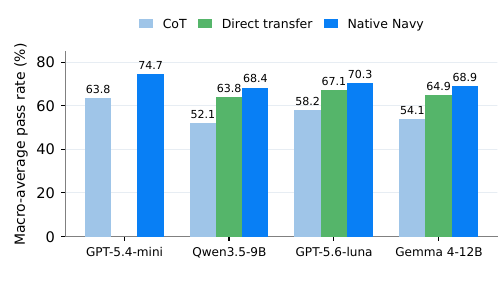}
\caption{Cross-Executor transfer: six-task macro-average pass rates (\%).
Transfer uses the GPT-5.4-mini-trained Navigator without updates; Native
trains the Navigator for the corresponding frozen Executor. Transfer is not
applicable to the source Executor, GPT-5.4-mini.}
\label{fig:cross-executor-transfer}
\end{figure}

Per-dataset Qwen3.5-9B results are provided in the supplement.

Figure~\ref{fig:cross-executor-transfer} shows that the transferred Navigator
improves the Qwen3.5-9B macro-average from 52.14 to
63.84, recovering much of the gain achieved by native training. This result
suggests that the Navigator does not merely memorize Executor-specific output
patterns. Its learned acceptance and repair behavior transfers from a
proprietary Executor to an open-weight model. Direct transfer also improves
GPT-5.6-luna and Gemma 4-12B by 8.90 and 10.80 points, respectively.
Executor-specific Navigator training provides further gains on all three
targets, indicating both transferable control behavior and a benefit from
adapting to the target Executor's errors.

Unified multi-task navigation is evaluated separately in the supplement.

\subsection{Cost and Budget Analysis}
\label{sec:cost}

We analyze both inference-time computation and the offline budget required to
train the Navigator.

\subsubsection{Inference Cost}
\label{sec:inference-cost}

\method{} accepts an attempt when it appears sufficient and requests another
Executor round when repair appears useful. Figure~\ref{fig:optimization-budget}
counts generated-output tokens across all Executor attempts and Navigator
messages. SteerNavy reaches 74.73\% at 334.79 tokens per example and 1.58
Exec--Navy rounds per example, compared with AFlow's 68.61\% at 404.79
tokens. This supports an accuracy--output-token trade-off, not a general
end-to-end compute or latency advantage. Input-history tokens, model-size
differences, and offline training costs are not captured by this measure.
Single-pass prompt optimizers such as OPRO and GEPA can have lower online
costs while retaining strong accuracy.

\subsubsection{Optimization Budget}
\label{sec:optimization-budget}

\method{} shifts part of the reasoning budget from repeated inference-time
sampling to offline Navigator training, including rollout collection, Verifier
labeling, adaptive data construction, and lightweight fine-tuning.
Figure~\ref{fig:optimization-budget} reports performance across promoted
Navigator checkpoints and the relationship between generated-output tokens and
held-out pass rate. Different tasks may peak at different rounds because each
checkpoint changes the subsequent rollout distribution. The promotion rule
therefore returns the checkpoint with the highest three-evaluation test mean,
not an independently selected validation checkpoint.
Overall, \method{} occupies a favorable accuracy--cost region. It requires
offline Navigator training and may use additional repair rounds, but reduces
reliance on repeatedly generating complete solutions for every test example.

\section{Conclusion}

We presented \method{}, a framework in which a small learned Navigator guides a
fixed LLM Executor. The Navigator learns when the current reasoning should be
accepted and, when necessary, provides actionable guidance for its repair.
Training uses four Verifier-labeled navigation outcomes together with adaptive
data balancing that follows the Navigator's changing failure profile.
Across six benchmarks, \method{} improves over strong test-time reasoning,
prompt optimization, memory-based, and workflow-optimization baselines while
achieving a favorable performance--cost trade-off. Its navigation behavior also
generalizes across tasks and transfers between proprietary and open-weight
Executors. These results support lightweight runtime navigation as a reusable
way to improve fixed LLM reasoning without modifying the Executor.

\section*{Acknowledgments}
This project was supported by the National Natural Science Foundation of China
(NSFC) under Grant No. 62661160235.

\bibliography{references}

\clearpage
\appendix
\raggedbottom
\setcounter{table}{0}
\setcounter{figure}{0}
\renewcommand{\thetable}{A\arabic{table}}
\renewcommand{\thefigure}{A\arabic{figure}}
\definecolor{NavyBlue}{HTML}{087FF5}
\definecolor{NavyGreen}{HTML}{55B56A}
\definecolor{NavyCoral}{HTML}{E96B68}
\definecolor{NavyTint}{HTML}{DCEEFF}

\section{Supplementary Overview}
\label{app:overview}

We describe the six benchmarks, training settings, and inference costs,
then examine how Navigator size, training labels, and the choice of Executor
affect pass rates. The remaining sections give the sampling rules and prompt,
trace four stop or repair decisions, and compare token use across datasets.

\section{Experimental Details}
\label{app:details}

\subsection{Dataset Splits and Verifiers}

We fix the splits in Table~\ref{tab:dataset-splits} before training.
All methods use the training split to collect trajectories or build prompts,
memories, and workflows. BFCL includes only single-turn tasks.
The Navigator sees the task and interaction history. The verifier checks
each answer separately against tests or reference labels.

\begin{table}[h]
\centering
\footnotesize
\setlength{\tabcolsep}{3pt}
\begin{tabular}{p{0.26\linewidth}ccp{0.39\linewidth}}
\toprule
\rowcolor{NavyTint}
\textbf{Dataset} & \textbf{Train} & \textbf{Test} & \textbf{Verifier} \\
\midrule
HumanEval & 66 & 98 & unit tests \\
MBPP & 180 & 270 & unit tests \\
LiveBench Code & 51 & 77 & task-specific code verifier \\
AIME & 90 & 60 & final integer match \\
MATH & 180 & 270 & normalized final answer \\
BFCL no-multiturn & 145 & 215 & structured function-call match \\
\bottomrule
\end{tabular}
\caption{Training and test examples by benchmark and verification criterion.}
\label{tab:dataset-splits}
\end{table}

For each training iteration, we average test accuracy over three runs
and report the highest mean across iterations. We use the test split for
checkpoint selection, with no independent validation set. This selection
can raise the reported score relative to evaluation on fresh examples.

\subsection{Inference and Optimization Settings}

We sample Executor outputs at temperature $0.2$, with a limit of 4,096
new tokens per math response and 2,048 per code or tool response. Each
Navigator message can contain up to 256 tokens. CoT generates one response
and CoT-SC samples three. Reflexion, memory-based methods, and SteerNavy
run for up to three rounds.

Before inference, OPRO and GEPA optimize prompts for five iterations.
ADAS and AFlow search for workflows over six iterations. Table~\ref{tab:app-training-settings}
lists the settings for training a separate Navigator on each task.

\begin{table}[t]
\centering
\footnotesize
\setlength{\tabcolsep}{4pt}
\begin{tabular}{p{0.42\linewidth}p{0.49\linewidth}}
\toprule
\rowcolor{NavyTint}
\textbf{Navigator setting} & \textbf{Value} \\
\midrule
Navigator base model & Qwen3.5-2B \\
Training objective & supervised Navy response prediction \\
Max sequence length & 4096 \\
Epochs per adaptive round & 3 \\
Per-device batch size & 2 \\
Gradient accumulation & 8 \\
Learning rate & $1\times10^{-4}$ \\
Gradient checkpointing & enabled \\
Candidate policy & adaptive sampling without a teacher \\
Checkpoint selection & highest three-evaluation test mean \\
\bottomrule
\end{tabular}
\caption{Navigator training settings used by the task-specialized SteerNavy runs.}
\label{tab:app-training-settings}
\end{table}

\subsection{GPT-5.4-mini Workflow Performance}
\label{app:mini-workflow-performance}

With GPT-5.4-mini, SteerNavy leads on five datasets
(Table~\ref{tab:app-mini-workflow-results}). Its largest gain over AFlow
is on AIME (16.67 percentage points). On MATH, ADAS leads with 68.89\%,
2.22 points above SteerNavy.

\begin{table*}[t]
\centering
\scriptsize
\setlength{\tabcolsep}{3.5pt}
\begin{tabular}{lrrrrrrr}
\toprule
\textbf{Method} & \textbf{HumanEval} & \textbf{MBPP} & \textbf{LiveCode}
& \textbf{AIME} & \textbf{MATH} & \textbf{BFCL} & \textbf{Avg.} \\
\midrule
ADAS & 91.84 & 82.96 & 77.53 & 43.33 & 68.89 & 36.28 & 66.81 \\
AFlow & 94.90 & 81.85 & 81.43 & 35.00 & 67.78 & 50.70 & 68.61 \\
\rowcolor{NavyTint}
\textbf{SteerNavy} & 96.94 & 89.63 & 90.90 & 51.67 & 66.67 & 52.56 & \textbf{74.73} \\
\bottomrule
\end{tabular}
\caption{Pass rates (\%) with GPT-5.4-mini. Avg. weights the six datasets equally.}
\label{tab:app-mini-workflow-results}
\end{table*}

\subsection{Workflow Baseline Budget}
\label{app:workflow-budget}

Table~\ref{tab:app-workflow-budget} measures inference after training or
workflow search. \textbf{Tok./Ex.} counts all generated tokens per example,
including Navigator messages but excluding prompts and verifier execution.
\textbf{Calls/Ex.} counts one workflow operator for ADAS and AFlow, or one
Executor attempt and its Navigator decision for SteerNavy. These are
workflow steps, not individual model requests.

ADAS and AFlow execute four operators per example. SteerNavy averages
1.58 rounds, ranging from 1.01 on MBPP to 2.36 on MATH. Shorter trajectories
can still generate more text: on BFCL, SteerNavy uses 129.93 tokens per
example, compared with 101.77 for AFlow.

\begin{table*}[t]
\centering
\scriptsize
\setlength{\tabcolsep}{3.5pt}
\begin{tabular}{lrrrrrr}
\toprule
\multirow{2}{*}{\textbf{Dataset}}
& \multicolumn{2}{c}{\textbf{ADAS}}
& \multicolumn{2}{c}{\textbf{AFlow}}
& \multicolumn{2}{c}{\textbf{SteerNavy}} \\
\cmidrule(lr){2-3}\cmidrule(lr){4-5}\cmidrule(lr){6-7}
& Tok./Ex. & Calls/Ex. & Tok./Ex. & Calls/Ex. & Tok./Ex. & Calls/Ex. \\
\midrule
HumanEval & 346.73 & 4.00 & 286.23 & 4.00 & 162.98 & 1.79 \\
MBPP & 200.31 & 4.00 & 195.29 & 4.00 & 73.61 & 1.01 \\
LiveCode & 531.73 & 4.00 & 521.51 & 4.00 & 215.70 & 1.39 \\
AIME & 873.98 & 4.00 & 821.15 & 4.00 & 854.28 & 1.52 \\
MATH & 576.35 & 4.00 & 502.80 & 4.00 & 572.24 & 2.36 \\
BFCL & 108.96 & 4.00 & 101.77 & 4.00 & 129.93 & 1.40 \\
\midrule
\rowcolor{NavyTint}
Macro avg. & 439.68 & 4.00 & 404.79 & 4.00 & 334.79 & 1.58 \\
\bottomrule
\end{tabular}
\caption{Mean generated tokens and workflow steps per test example with GPT-5.4-mini.}
\label{tab:app-workflow-budget}
\end{table*}

\section{Additional Navigation Experiments}
\label{app:additional-experiments}

\subsection{Navigator Capacity and Verifier Noise}
\label{app:capacity-noise}

Doubling the Navigator from 2B to 4B parameters raises the six-task
average by 0.39 percentage points (Table~\ref{tab:capacity-noise}).
When we randomly flip 10\% of the training labels, the 2B model drops
from 74.73\% to 73.85\%. Test labels stay fixed.

\begin{table}[t]
\centering
\footnotesize
\setlength{\tabcolsep}{5pt}
\caption{Navigator size and training-verifier noise. Scores are six-task
macro-average pass rates (\%); test labels remain clean.}
\label{tab:capacity-noise}
\begin{tabular}{lrrr}
\toprule
Navigator & Clean & 10\% noise & Drop \\
\midrule
0.8B & 72.35 & 71.10 & 1.25 \\
\rowcolor{NavyTint}
2B & 74.73 & 73.85 & 0.88 \\
4B & 75.12 & 74.30 & 0.82 \\
\bottomrule
\end{tabular}
\end{table}

\subsection{Cross-Executor Transfer by Dataset}
\label{app:cross-executor-details}

A 2B Navigator trained using GPT-5.4-mini trajectories is transferred directly
to the frozen Qwen3.5-9B Executor. Transfer updates neither model. Native
training instead fits the Navigator on Qwen3.5-9B rollouts while keeping the
Executor frozen. Table~\ref{tab:app-cross-executor-details} shows that transfer
improves over CoT on all six datasets, while target-Executor training provides
a further gain on each. Both settings use the same inference budgets.

\begin{table}[t]
\centering
\footnotesize
\setlength{\tabcolsep}{4pt}
\caption{Per-dataset cross-Executor transfer to Qwen3.5-9B. Scores are pass
rates (\%); Avg. is the six-task macro-average.}
\label{tab:app-cross-executor-details}
\begin{tabular}{lrrr}
\toprule
Benchmark & CoT & Transfer & Native \\
\midrule
HumanEval & 89.80 & 95.68 & 97.96 \\
MBPP & 75.19 & 81.85 & 84.44 \\
LiveBench Code & 35.06 & 44.41 & 48.05 \\
AIME & 18.33 & 35.13 & 41.67 \\
MATH & 58.52 & 81.72 & 90.74 \\
BFCL & 35.95 & 44.22 & 47.44 \\
\midrule
\rowcolor{NavyTint}
Avg. & 52.14 & 63.84 & 68.38 \\
\bottomrule
\end{tabular}
\end{table}

\subsection{Unified Multi-Task Navigation}
\label{app:unified-navigation}

We train one Navigator on examples from all six tasks. With the same
GPT-5.4-mini Executor, this shared model scores 72.18\%, compared with
74.73\% for six specialized Navigators (Table~\ref{tab:unified-navigation}).
Here each task contributes training examples; in cross-task transfer,
the target task is unseen during training.

\begin{table}[t]
\centering
\footnotesize
\caption{Unified navigation with GPT-5.4-mini. Scores are six-task
macro-average pass rates. Unified SteerNavy shares one Navigator across tasks.}
\label{tab:unified-navigation}
\begin{tabular}{lr}
\toprule
Method & Avg. (\%) \\
\midrule
SteerNavy, unified & 72.18 \\
\rowcolor{NavyTint}
SteerNavy, task-specific & 74.73 \\
\bottomrule
\end{tabular}
\end{table}

\section{Navy Data Construction}
\label{app:four-buckets}

We label each Executor attempt with a binary verifier result $v_t$.
The Navigator action $a_t$ and, for repairs, the next result $v_{t+1}$
determine which examples enter the four training pools:
\[
c_t =
\begin{cases}
\mathrm{CS}, & v_t=1,\ a_t=\textsc{Accept},\\
\mathrm{RS}, & v_t=0,\ a_t=\textsc{Repair},\ v_{t+1}=1,\\
\mathrm{FS}, & v_t=0,\ a_t=\textsc{Accept},\\
\mathrm{MS}, & v_t=1,\ a_t=\textsc{Repair}.
\end{cases}
\]
We keep the original messages for correct stops (CS) and successful
repairs (RS). Failed repairs contribute to rollout statistics only.
For a false stop (FS), we turn the verifier diagnostic into a short repair
instruction. For a missed stop (MS), we replace the revision request with
an acceptance message.

\subsection{Adaptive Data Balancing}
\label{app:data-balancing}

At adaptive round $k$, the sampler computes
\[
\begin{aligned}
    f_k&=\frac{n_k^{\mathrm{FS}}}{T_k}, &
    m_k&=\frac{n_k^{\mathrm{MS}}}{T_k},\\
    g_k&=\frac{s_k^{\mathrm{final}}-s_k^{(1)}}{R_k}, &
    u_k&=\max(0,0.10-g_k).
\end{aligned}
\]
Across $T_k$ labeled steps, $f_k$ and $m_k$ are the fractions of false
and missed stops. Across $R_k$ rollouts, $g_k$ is the change in solve rate
from the first attempt to the last. The repair weight increases when this
gain falls below ten percentage points.

\begin{center}
\footnotesize
\setlength{\tabcolsep}{4pt}
\begin{tabular}{lcc}
\toprule
\rowcolor{NavyTint}
Pool & Raw weight & Clip range \\
\midrule
CS & $0.50+0.40m_k-0.10f_k$ & $[0.45,0.58]$ \\
RS & $0.50+0.35u_k+0.10f_k$ & $[0.42,0.55]$ \\
\midrule
FS & $0.67+0.55f_k-0.20m_k$ & $[0.58,0.75]$ \\
MS & $0.33+0.70m_k-0.10f_k$ & $[0.25,0.42]$ \\
\bottomrule
\end{tabular}
\end{center}

We clip each weight, then normalize within each pair. CS and RS share
70\% of the training examples; FS and MS share the remaining 30\%.
We round the resulting counts to fit the candidate set. If a pool runs
short, we draw on earlier verifier-consistent examples and redistribute
any remaining slots in proportion to the available weights.

\noindent\begin{minipage}{\linewidth}
\section{Prompt and Output Format}
\label{app:prompts}

The prompt separates previous turns from the current attempt so the
Navigator can check whether the Executor addressed an earlier request.

\begin{tcolorbox}[title=Navigator control prompt, colback=NavyBlue!2, colframe=NavyBlue!65, colbacktitle=NavyTint, coltitle=black, boxrule=0.4pt, arc=1pt]
\begin{lstlisting}[numbers=none,basicstyle=\ttfamily\scriptsize,columns=fullflexible,frame=none,breaklines=true]
Problem:
{visible task and public constraints}

Previous interaction:
{earlier Exec outputs and Navigator messages, if any}

Current Exec output:
{executor_output}

Decide whether the current output should be accepted.
Write exactly two sections:

Judgment: Correct or Incorrect

Message to Exec:
{one short stop or repair instruction}
\end{lstlisting}
\end{tcolorbox}
\end{minipage}

A \texttt{Correct} judgment ends the interaction. For an
\texttt{Incorrect} judgment, the message identifies what to change, such
as a missing argument or a duplicate call. The task determines the
expected answer format:

\begin{center}
\footnotesize
\setlength{\tabcolsep}{3pt}
\begin{tabular}{p{0.25\linewidth}p{0.66\linewidth}}
\toprule
\rowcolor{NavyTint}
\textbf{Dataset type} & \textbf{Executor-side constraint} \\
\midrule
Math & Return a normalized final answer. \\
Code & Return executable Python with the tested signature. \\
BFCL & Return valid structured calls without prose. \\
\bottomrule
\end{tabular}
\end{center}

\section{Exec--Navy Inference Workflow}
\label{app:workflow}

The Executor proposes an answer. If Navy requests a repair, we append
its message to the history and ask the same Executor to revise.
The loop ends on acceptance or after three rounds. During evaluation,
a passing verifier result can also end the loop. The verifier result
is never part of the Navigator input.

\lstdefinestyle{appendixcase}{
    xleftmargin=0pt,
    basicstyle=\ttfamily\scriptsize,
    breaklines=true,
    columns=fullflexible,
    keepspaces=true,
    showstringspaces=false,
    numbers=none,
    frame=none,
    aboveskip=1pt,
    belowskip=1pt
}

\tcbset{
    appcase/.style={
        enhanced,
        breakable,
        lines before break=8,
        title after break={\tcbtitletext\ (continued)},
        boxrule=0.35pt,
        arc=1.5pt,
        left=3pt,
        right=3pt,
        top=3pt,
        bottom=2pt,
        before skip=4pt,
        after skip=5pt,
        fonttitle=\bfseries\scriptsize,
        coltitle=black,
        boxed title style={boxrule=0pt,arc=1pt,outer arc=1pt},
        attach boxed title to top left={xshift=3pt,yshift=-1pt},
        before upper={\vspace{1pt}}
    },
    appcasegood/.style={appcase,colback=NavyBlue!2,colframe=NavyBlue!65,colbacktitle=NavyTint},
    appcaserepair/.style={appcase,colback=NavyGreen!3,colframe=NavyGreen!80,colbacktitle=NavyGreen!18},
    appcasefail/.style={appcase,colback=NavyCoral!3,colframe=NavyCoral!80,colbacktitle=NavyCoral!16}
}

\section{Qualitative Inference Cases}
\label{app:examples}

Cases 1 and 2 show first-round acceptance. Cases 3 and 4 show how the
Executor revises a tool call or a numerical answer. The traces are
abridged; verifier annotations describe the outcome of each attempt.

\noindent\begin{minipage}{\linewidth}
\subsection{Stopping on Correct Outputs}

\begin{tcolorbox}[appcasegood,unbreakable,title=Case 1: BFCL correct stop]
\begin{lstlisting}[style=appendixcase]
Task:
Fetch religion history and influences for the Persian
Empire and the Mauryan Empire.

Exec round 1:
ancient_empires.get_religion_info(
    empire_name="Persian Empire",
    include_influences=true)
ancient_empires.get_religion_info(
    empire_name="Mauryan Empire",
    include_influences=true)

Verifier: Pass. Both calls and their arguments match.

Navy round 1:
Judgment: Correct
Message to Exec:
The current output satisfies the task.
Stop here and do not make unnecessary revisions.

Outcome: Both calls are accepted in round 1.
\end{lstlisting}
\end{tcolorbox}
\end{minipage}

\begin{tcolorbox}[appcasegood,unbreakable,title=Case 2: MBPP correct stop]
\begin{lstlisting}[style=appendixcase]
Task: Implement max_product(arr), returning the pair
with the highest product.

Exec round 1:
def max_product(arr):
    a = sorted(arr)
    p1 = a[0] * a[1]
    p2 = a[-1] * a[-2]
    if p1 > p2:
        return (a[1], a[0])
    return (a[-2], a[-1])

Verifier: Pass. The code compares the products of
the two smallest and two largest values.

Navy round 1:
Judgment: Correct
Message to Exec:
The current output satisfies the task.
Stop here and do not make unnecessary revisions.

Outcome: The first implementation is accepted.
\end{lstlisting}
\end{tcolorbox}

\subsection{Repairing Before Stopping}

\begin{tcolorbox}[appcaserepair,unbreakable,title=Case 3: BFCL duplicate-call repair]
\begin{lstlisting}[style=appendixcase]
Task: Call quadratic_roots for two equations.

Exec round 1:
quadratic_roots(a=3,b=7,c=2)
quadratic_roots(a=5,b=-4,c=1)
quadratic_roots(a=3,b=7,c=2)
quadratic_roots(a=5,b=-4,c=1)

Verifier: Fail. Each call appears twice.

Navy round 1:
Judgment: Incorrect
Message to Exec:
Expected exactly 2 calls. Return each required
quadratic_roots call once, with the same arguments.

Exec round 2:
quadratic_roots(a=3,b=7,c=2)
quadratic_roots(a=5,b=-4,c=1)

Verifier: Pass. Both calls match.

Navy round 2:
Judgment: Correct
Message to Exec:
The current output satisfies the task. Stop here
and do not make unnecessary revisions.

\end{lstlisting}
\end{tcolorbox}

\begin{tcolorbox}[appcaserepair,title=Case 4: AIME repair then stop]
\begin{lstlisting}[style=appendixcase]
Task: A convex equilateral hexagon has parallel
opposite sides. Lines through alternate sides form
a triangle of sides 200, 240, 300. Find the hexagon
side length.

Exec round 1:
Exec computes s = 740 / 8 = 92.5.
Verifier: Fail.

Navy round 1:
Judgment: Uncertain
The loop requests another attempt.

Exec round 2:
1/s = 1/200 + 1/240 + 1/300 = 1/80.
Final answer: 80. Verifier: Pass.

Navy round 2:
Judgment: Correct

\end{lstlisting}
\end{tcolorbox}

\subsection{Baseline Failure Modes}

Extra rounds can repeat an error or replace a correct answer.
The code and tool examples illustrate the first pattern; the math
examples illustrate the second.

\begin{tcolorbox}[appcasefail,unbreakable,title=Baseline contrast: extra rounds can drift]
\begin{lstlisting}[style=appendixcase]
BFCL:
Reasoning Bank repeats JSON-style quadratic_roots calls for
three rounds; the required BFCL call format is never produced.

Code:
On MBPP max_product, AWM/Reflexion rewrites the pair logic
but still fails the negative-product ordering test.
On LiveBench Code, a baseline repeats a body-only return
statement and receives SyntaxError in all three rounds.

Math:
On AIME, Reasoning Bank reaches 204 in rounds 1/2 but
changes the final answer to 132 in round 3.
On MATH, AWM reaches 62^\circ in round 2 but changes the
final answer to 118^\circ in round 3.

\end{lstlisting}
\end{tcolorbox}

\section{Training Diagnostics}
\label{app:training-diagnostics}

Each training round generates new trajectories. Figure~\ref{fig:rq4-learning}
tracks pass rates across rounds, while Figure~\ref{fig:rq5-behavior}
shows the outcomes that guide sampling for the next round.

\par\smallskip\noindent\begin{minipage}{\linewidth}
\centering
\includegraphics[width=.90\linewidth]{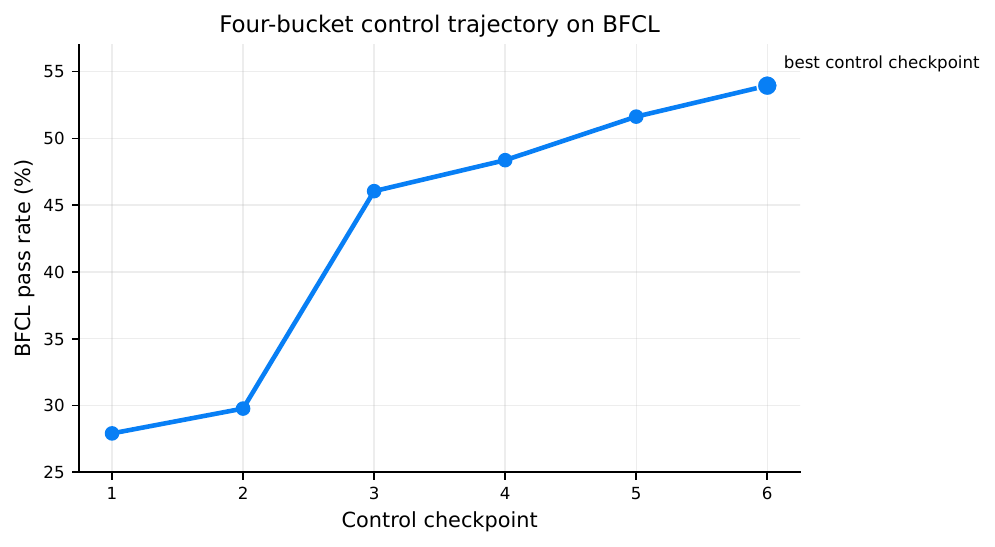}
\captionof{figure}{Pass rates during adaptive training.}
\label{fig:rq4-learning}
\end{minipage}\par\smallskip

\noindent\begin{minipage}{\linewidth}
\centering
\includegraphics[width=.90\linewidth]{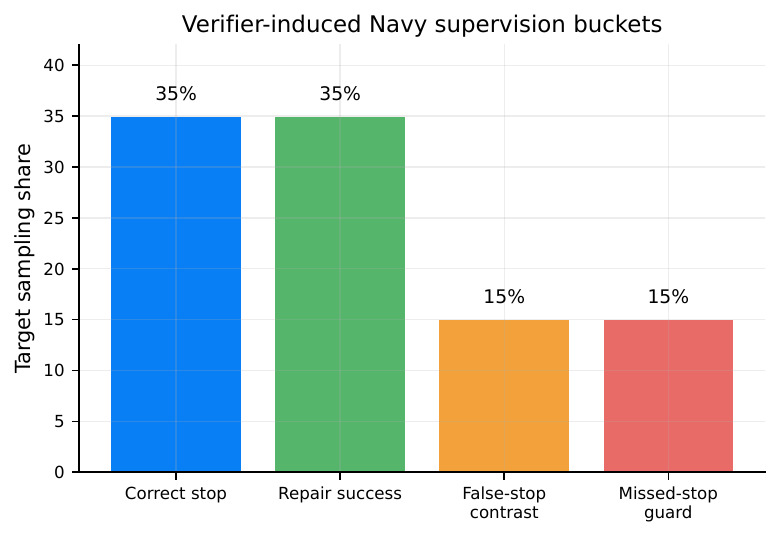}
\captionof{figure}{Verifier-induced Navy behavior buckets used for adaptive data construction.}
\label{fig:rq5-behavior}
\end{minipage}\par\smallskip

\begin{figure*}[p]
\centering
\begin{minipage}{0.96\textwidth}
\section{Token Use and Pass Rates by Dataset}
\label{app:per-dataset-token-figures}

Figures~\ref{fig:app-perf-token-humaneval}--\ref{fig:app-perf-token-math}
plot pass rate against generated tokens per example with GPT-5.4-mini.
On the three coding tasks, SteerNavy uses fewer tokens than either
learned workflow while achieving a higher pass rate.
\end{minipage}\par\medskip

\begin{minipage}[t]{0.48\textwidth}
\centering
\includegraphics[width=0.92\linewidth]{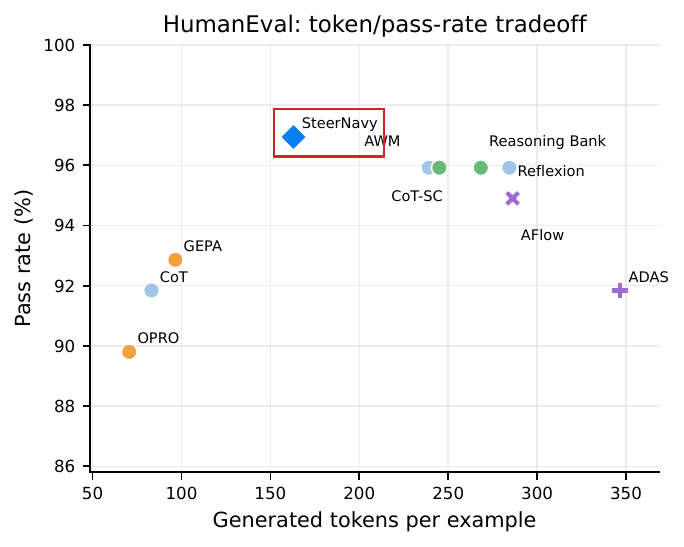}
\caption{HumanEval performance--token tradeoff.}
\label{fig:app-perf-token-humaneval}
\end{minipage}\hfill
\begin{minipage}[t]{0.48\textwidth}
\centering
\includegraphics[width=0.92\linewidth]{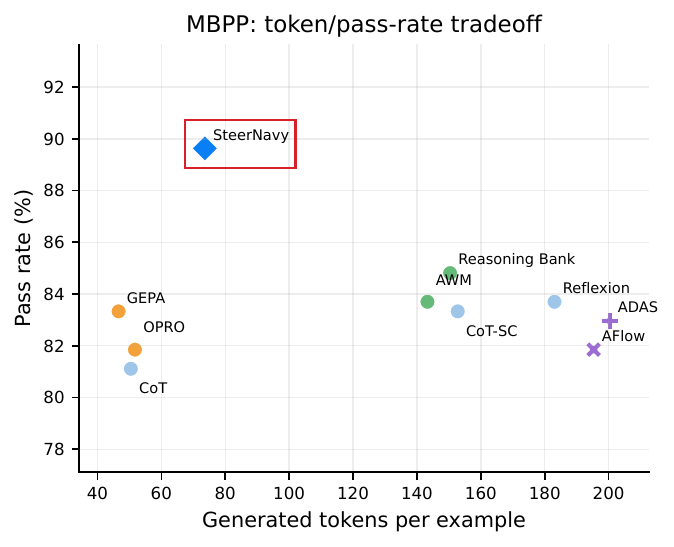}
\caption{MBPP performance--token tradeoff.}
\label{fig:app-perf-token-mbpp}
\end{minipage}
\par\medskip
\begin{minipage}[t]{0.48\textwidth}
\centering
\includegraphics[width=0.92\linewidth]{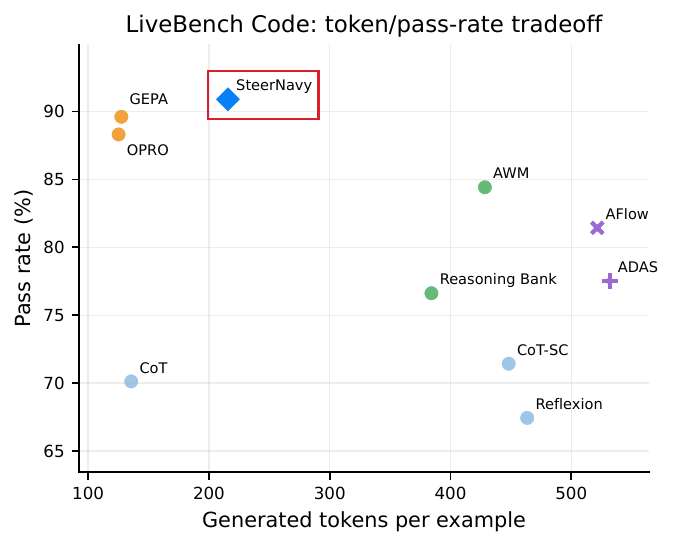}
\caption{LiveBench Code performance--token tradeoff.}
\label{fig:app-perf-token-livebench-code}
\end{minipage}\hfill
\begin{minipage}[t]{0.48\textwidth}
\centering
\includegraphics[width=0.92\linewidth]{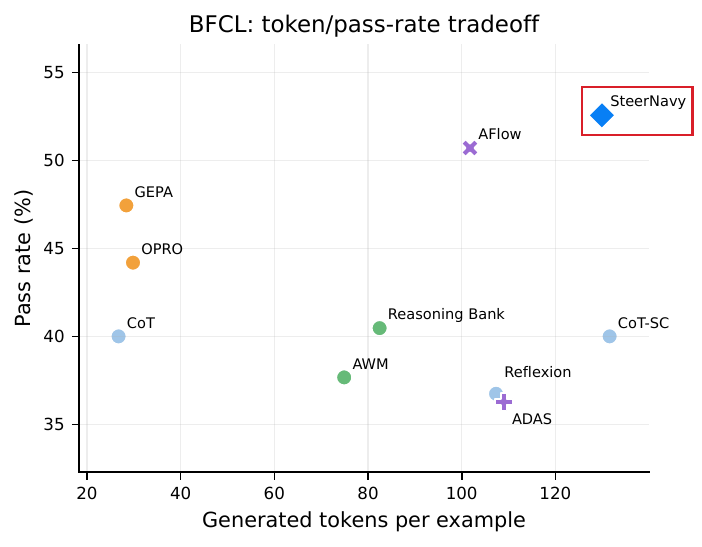}
\caption{BFCL performance--token tradeoff.}
\label{fig:app-perf-token-bfcl}
\end{minipage}
\par\medskip
\begin{minipage}[t]{0.48\textwidth}
\centering
\includegraphics[width=0.92\linewidth]{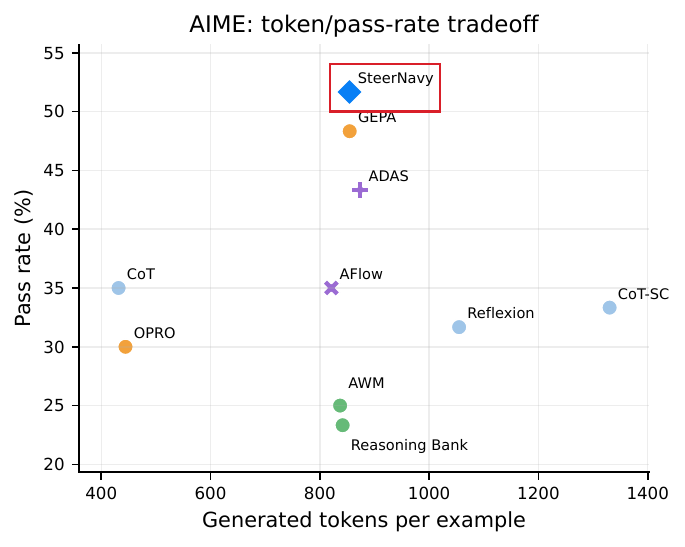}
\caption{AIME performance--token tradeoff.}
\label{fig:app-perf-token-aime}
\end{minipage}\hfill
\begin{minipage}[t]{0.48\textwidth}
\centering
\includegraphics[width=0.92\linewidth]{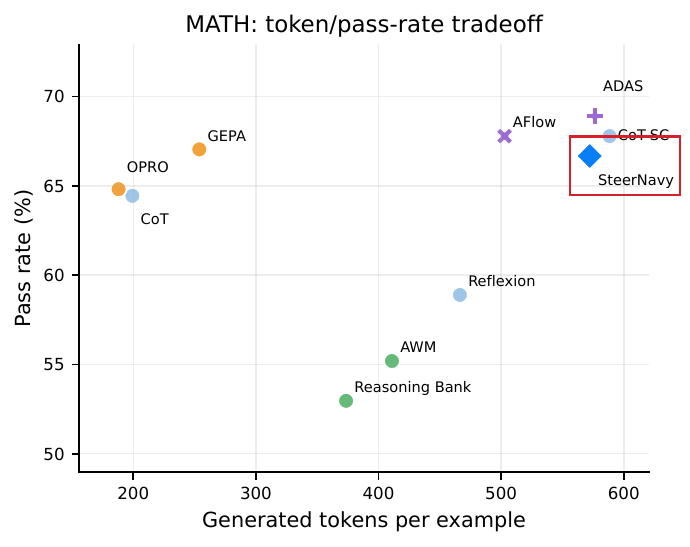}
\caption{MATH performance--token tradeoff.}
\label{fig:app-perf-token-math}
\end{minipage}
\end{figure*}

\end{document}